\documentclass[conference]{IEEEtran}

\usepackage{times}
\usepackage[numbers]{natbib}
\usepackage{multicol}
\usepackage[bookmarks=true]{hyperref}
\usepackage{xcolor}

\usepackage{glossaries}
\glsdisablehyper
\newacronym{rl}{RL}{Reinforcement Learning}
\newacronym{ppo}{PPO}{Proximal Policy Optimization}
\newacronym{gru}{GRU}{Gated Recurrent Unit}
\newacronym[longplural={Long Short-Term Memories}]{lstm}{LSTM}{Long Short-Term Memory}
\newacronym{pomdp}{POMDP}{Partially Observable Markov Decision Process}
\newacronym{mlp}{MLP}{Multilayer Perceptron}
\newacronym{cnn}{CNN}{Convolutional Neural Network}
\newacronym{llm}{LLM}{Large Language Model}
\newacronym{mjx}{MJX}{MuJoCo XLA}

\usepackage{graphicx}
\usepackage{amsmath}
\usepackage{amssymb}
\usepackage{booktabs}
\usepackage{tabularx}
\usepackage{multirow}
\usepackage{xspace}
\usepackage{float}
\usepackage[capitalise,noabbrev]{cleveref}
\usepackage{placeins}
\usepackage{balance}

\newcommand{\OURS}{\textsc{Forget-Me-Not}\xspace}

\definecolor{urlgold}{RGB}{201,155,30}

\newcommand{\dummydata}[1][]{\unskip}

\makeatletter
\providecommand\captionof[1]{\def\@captype{#1}\caption}
\let\heroless@maketitle\@maketitle
\renewcommand{\@maketitle}{\heroless@maketitle
\setcounter{figure}{0}%
\begin{center}
  \vspace*{4pt}
  {\hypersetup{pdfborder={0 0 0}}\href{https://forget-me-not-rl.github.io}{\fontsize{10}{12}\selectfont\ttfamily\bfseries\textcolor{urlgold}{forget-me-not-rl.github.io}}}\\[12pt]
  \includegraphics[width=\textwidth]{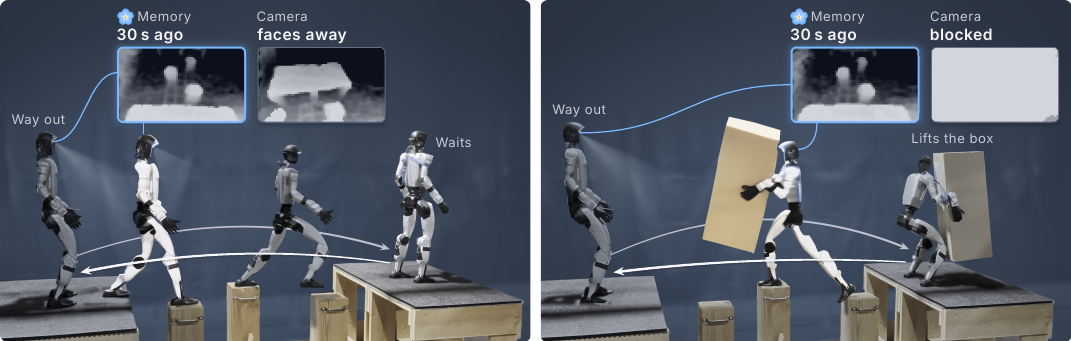}
  \captionof{figure}{
    With \OURS, the Unitree G1 walks over stepping stones to a second platform, waits there for a period of time, and then walks backwards over the stones that it no longer sees (left) or carries a box that hides them (right).
    As the policy only has access to proprioception and the depth image of the front-facing camera, long-lasting and accurate memory of previous observations is essential for completing the task.
  }
  \label{fig:hero}
\end{center}
}
\makeatother

\begin{document}

\title{Forget-Me-Not:\\Long-horizon Visual Memory for Humanoid Control with Large-Scale Reinforcement Learning}

\author{Nico Bohlinger$^{1,\dagger}$, Jan Peters$^{1}$, Carmelo Sferrazza$^{2}$\\
$^{1}$Technical University of Darmstadt\qquad $^{2}$Amazon FAR (Frontier AI \& Robotics)\\
{\normalsize $^{\dagger}$Work done as an intern at Amazon FAR}}

\maketitle

\begin{abstract}
\gls{rl} enables humanoids to learn agile whole-body skills directly from depth images.
However, the real world is highly partially observable, so policies must be able to remember observations multiple seconds or even minutes ago.
We propose \OURS, an architecture that keeps a long-horizon visual memory for \gls{rl} policies in three ways.
First, we build on Transformer-XL and let our policy attend over a context of past observation encodings, whose entries are managed not according to first-in-first-out but based on their attention scores.
Second, we train an odometer network to estimate the robot's pose, which is used to tag each memory entry, and, in motion-tracking tasks, combined with the reference trajectory to reduce tracking drift.
Third, we use auxiliary heads to predict height samples and other relevant privileged information to shape the memory representations.
We apply \OURS to challenging locomotion, loco-manipulation, and motion-tracking tasks that require long-horizon memory.
\OURS enables the Unitree G1, with a front-facing depth camera, to walk over stepping stones forward, wait for a specified time, and then walk back over the stones that are no longer visible or carry back a box that fully occludes the view.
In a cluttered environment, \OURS enables the G1 to follow motion trajectories accurately, while avoiding obstacles in front and behind it, and substantially reducing the tracking drift in the horizontal plane on chains of reference motions of up to 10 minutes.
\end{abstract}
\glsresetall

\IEEEpeerreviewmaketitle

\section{Introduction}
Robot learning has made significant advances in recent years and promises to enable robots to perform complex tasks autonomously.
However, the real world is inherently partially observable, making it a challenging place for autonomous robots, which need to rely on limited but high-dimensional exteroceptive sensors, such as cameras, depth, or tactile sensors, to perceive their environment.
Furthermore, many complex tasks are also long-horizon in nature, requiring the robot to consider previous observations over extended periods of time while still maintaining high-frequency control to remain agile and responsive.
These three axes --- high-dimensional sensors, long-horizon reasoning, and high-frequency control --- lead to an explosion in the complexity of the robot's decision-making problem.
Classical robotics pipelines handle this complexity through modular state estimation, explicit mapping, and hand-crafted abstractions.
In contrast, \gls{rl} approaches have shown tremendous success in learning more complex and robust whole-body behaviors.
These methods benefit from the end-to-end gradient flow from raw observations to actions but must directly deal with the exploding observation space.
Therefore, most existing perceptive \gls{rl} policies rely only on the current observation or short visual histories well below a single second.

Scaling visual memory beyond this short horizon in large-scale \gls{rl} is difficult.
Extending a Transformer's context \citep{vaswani2017attention} to cover a whole task quickly becomes expensive, as every stored observation costs computation time and memory across thousands of parallel environments.
Recurrent networks \citep{hochreiter1997long, cho2014learning} and state space models \citep{gu2023mamba, dao2024transformers} keep this cost constant, but have to compress all the past observations into a single latent.
Transformer-XL \citep{dai2019transformer} instead keeps individual latents in a fixed-size memory without gradients, while backpropagating only through the ones from the current rollout.
However, because this memory is updated first-in-first-out, it still cannot reach beyond its predefined length, and typical rollouts in parallelized \gls{rl} are too short for effective long-horizon gradients.

\begin{figure*}[!t]
  \centering
  \includegraphics[width=\textwidth]{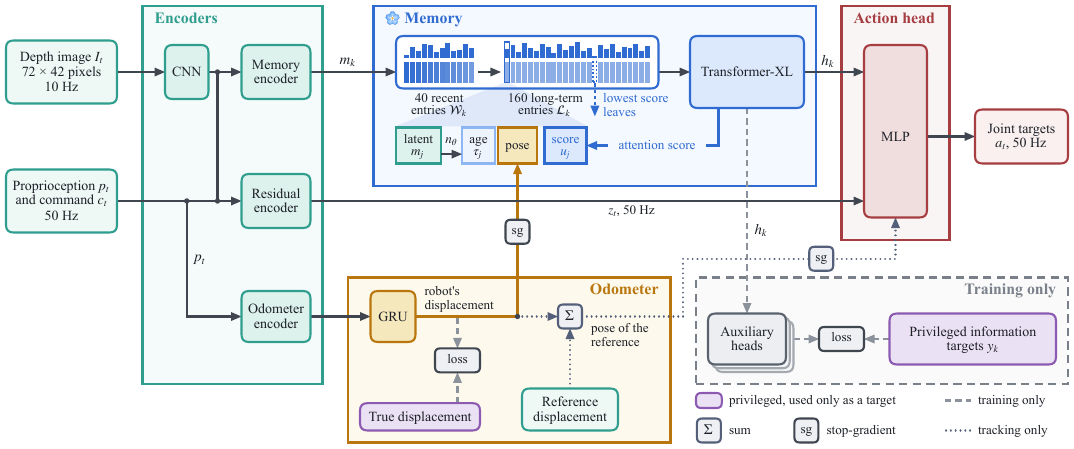}
  \caption{
    Overview of the \OURS policy architecture.
    The Transformer-XL attends over a memory of recent and long-term entries at 10 Hz, while a residual path handles the current observations at 50 Hz.
    A single entry consists of the encoded observation latent, age, attention score, and a pose tag that is updated by the learned odometer.
    The dashed parts are used only during training, and the dotted parts only in the tracking task.
  }
  \label{fig:architecture}
\end{figure*}

In this work, we propose \OURS, an architecture for training \gls{rl} policies with long-horizon visual memory (\cref{fig:architecture}).
We build on Transformer-XL, but instead of updating the memory first-in-first-out, \OURS keeps a short window of recent latents and selects long-term memory entries by their accumulated attention scores \citep{zhang2023h2o, jo2024a2sf}, allowing relevant observations to stay far beyond the predefined memory length.
To relate older entries to the robot's current state, each entry stores its age and a pose tag from a learned odometer network.
In motion tracking, we also combine the odometer with the reference trajectory to reduce the tracking drift in the horizontal plane.
During \gls{ppo} \citep{schulman2017proximal} training, we use long rollouts to extend the gradient flow, auxiliary heads predicting privileged information such as height samples around the robot to shape the memory, and an asymmetric critic \citep{pinto2018asymmetric} with its own memory.

We evaluate \OURS in simulation and on the real Unitree G1 humanoid (\cref{fig:hero}) using its front-facing depth camera across locomotion, loco-manipulation, and whole-body motion tracking tasks (\cref{fig:teaser}).
We test how long and how much the policy can remember, how it tracks time, handles different viewpoints under occlusion, and limits drift, inside and beyond its training ranges.
Across these tasks, \OURS significantly outperforms standard \gls{rl} memory baselines and typical memory backbones.
In our stepping stones environment, \OURS matches a privileged oracle policy when walking over a corridor of stones, waiting on a platform, and walking backwards over the same stones that are no longer visible, while generalizing to longer waiting times and corridors twice as long as in training.
On the platform, \OURS can also pick up one of two boxes that partially or fully block the camera view and carry it back across the stones, just from memory.
In cluttered rooms, \OURS tracks chains of reference motions for up to 10 minutes, four times longer than in training, while avoiding obstacles in front of and behind the robot and substantially reducing horizontal drift, without relying on any external motion capture system.
Altogether, our results show that end-to-end visual \gls{rl} policies can maintain and act on long-horizon memories to solve challenging humanoid tasks.
\section{Related Work}

Over recent years, deep \gls{rl} has enabled legged robots to achieve agile locomotion across rough terrain, parkour obstacles, and diverse embodiments \citep{lee2020learning, kumar2021rma, rudin2022learning, miki2022learning, agarwal2022legged, zhuang2023robot, cheng2024extreme, hoeller2024anymal, zhuang2024humanoid, bohlinger2024onepolicy, bohlinger2025gait, stasica2025bridge}.
However, most perceptive policies still rely on stacking a short history window of recent observations \citep{imai2021vision, yang2021learning, ji2022concurrent}, recurrent networks \citep{agarwal2022legged, zhuang2023robot}, separate mapping modules \citep{miki2022learning, hoeller2024anymal, aditya2025robust}, local volumetric memories \citep{yang2023neural}, or blending a few recent depth frames \citep{lee2026echo}.
This works well for forward-facing locomotion, where the terrain only has to be remembered until the robot steps on it shortly after.
Only a few recent works explore longer memory horizons for more complex tasks.
\citet{luo2026look} use a DeltaNet \citep{yang2024parallelizing} backbone so a quadruped with a front-facing depth camera can walk and jump backwards over simple blocks which were seen while walking forward.
For navigation, \citet{magnus2026remember} learn a spatial matrix memory for long-horizon maze exploration.
LocoFormer \citep{liu2025locoformer} trains a Transformer-XL policy with a 20 s context to implicitly infer embodiment parameters from only proprioception.
In contrast, \OURS learns a long-horizon visual memory from depth images that keeps relevant observations over multiple minutes.

To integrate memory in \gls{rl}, recurrent architectures such as \glspl{lstm} \citep{hochreiter1997long} and \glspl{gru} \citep{cho2014learning} are widely used \citep{hausknecht2015deep, kapturowski2019recurrent, ni2022recurrent, li2026rapid}.
However, like state space models such as Mamba-2 \citep{gu2023mamba, dao2024transformers} and linear attention models such as DeltaNet \citep{schlag2021linear, yang2024parallelizing}, they have to compress all past observations into a fixed-size hidden state or state matrix.
Transformer-XL \citep{dai2019transformer} instead extends Transformers \citep{vaswani2017attention} with a memory of past latents, which \citet{parisotto2020stabilizing} stabilize for \gls{rl}.
In its standard form, Transformer-XL still drops the oldest memory entries first, so prior work compresses them \citep{rae2020compressive} or learns how long each entry should be kept \citep{sukhbaatar2021expire}.
The Scene Memory Transformer \citep{fang2019scene} keeps all past observations, together with the agent's pose, but its memory grows with the episode length.
In manipulation, recent works add long-horizon memory to imitation and vision-language-action policies using test-time training \citep{jiang2026robottt}, gated memory windows \citep{gao2026gated}, or a learned selector that stores a few key past observations in a buffer \citep{rath2026keyframe}.
To keep a fixed memory size without simply dropping older entries over time, \gls{llm} methods such as H2O \citep{zhang2023h2o} keep recent tokens and those with the highest accumulated attention scores, while A2SF \citep{jo2024a2sf} adds a forgetting factor.
We build on this idea and manage our memory entries based on their attention scores, and train a perceptive \gls{rl} policy for humanoid control, while also tagging each entry with its age and the robot's pose.

For humanoids, recent works learn challenging locomotion over terrain with sparse footholds such as stepping stones and beams \citep{zhuang2024humanoid, long2024learning, wang2025beamdojo, zhang2026rpl}, as well as box carrying and visual loco-manipulation \citep{dao2023sim, zhang2025falcon, he2025viral, wang2026vlk}.
Following DeepMimic \citep{peng2018deepmimic}, whole-body motion tracking has also become a standard approach for learning expressive humanoid skills \citep{he2024omnih2o, cheng2024expressive, he2025asap, chen2025gmt, liao2025beyondmimic, luo2026sonic, bohlinger2026xmimic, do2026crossbfm}.
However, most of these policies are blind and track the reference motion in the robot's local frame, where small errors accumulate and cause the robot to drift away from the reference trajectory in the horizontal plane \citep{archon2026anchor1}.
Perceptive trackers add visual observations of the terrain or scene \citep{allshire2025visual, wu2026perceptive, krishna2026vibe, li2026pgmt, wang2026perceptive, wang2026pbfm, hu2026halo}, but rely on external elevation maps or only short visual histories, and depth-based trackers lose track of objects once they leave the camera view \citep{hu2026halo}.
In contrast, \OURS enables humanoids to remember terrain and obstacles outside the camera view across locomotion, loco-manipulation, and motion tracking, while reducing horizontal drift without an external motion capture system.
\section{Long-horizon Visual Memory for Humanoid Control with Large-Scale RL}
\label{sec:method}

\begin{figure*}[t]
  \centering
  \includegraphics[width=\textwidth]{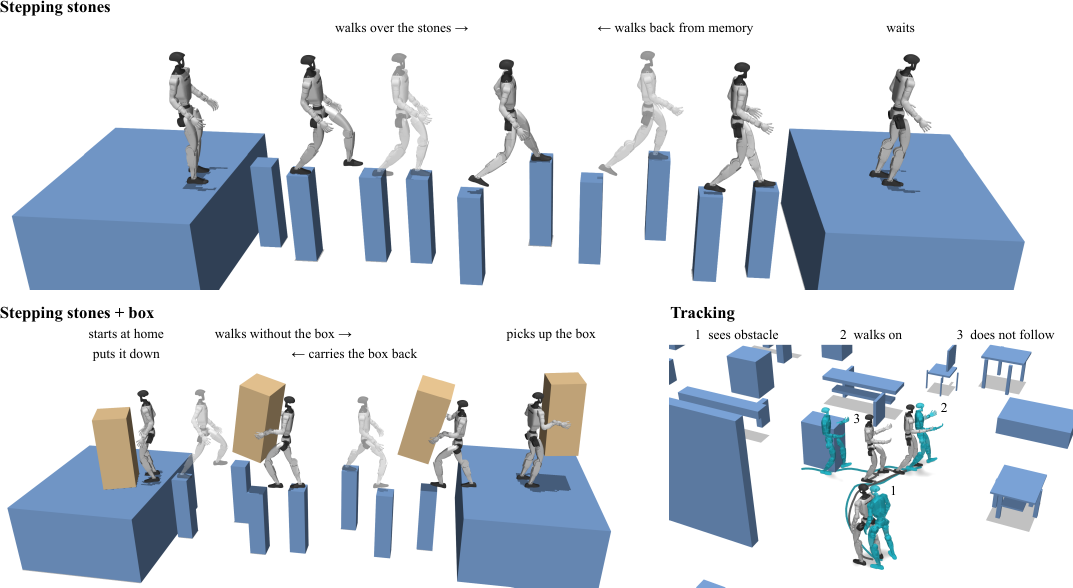}
  \caption{
    Our stepping stones without box (top), stepping stones with box (bottom left), and motion tracking (bottom right) tasks.
    In the stepping stones tasks, the robot walks over the stones (pale), waits on the second platform, and either walks backwards over the stones from memory (solid) or carries back a box that blocks the camera view.
    In the tracking task, the robot follows a human reference trajectory (teal) while avoiding obstacles in a cluttered room.
  }
  \label{fig:teaser}
\end{figure*}

We formulate controlling a humanoid robot from its onboard sensors as a \gls{pomdp}, where the observation $o_t=(p_t,c_t,I_t)$ at each time step $t$ consists of the proprioceptive observations $p_t$ (joint positions and velocities, previous action, base angular velocity, projected gravity vector, and a gait clock in the stepping stones tasks), the task command $c_t$, and the latest depth image $I_t$.
In sync with $p_t$ and $c_t$, the policy outputs actions at 50 Hz, while we encode a new depth image only at 10 Hz.
Each action $a_t$ specifies the target positions for all joints of the humanoid, which are tracked by a PD controller.

\subsection{Policy Architecture}
\label{sec:architecture}

To handle the different rates of the camera and the policy output, \OURS splits the policy into a memory backbone running at 10 Hz and an action head running at 50 Hz (see \cref{fig:architecture}).
As the memory backbone, we use a Transformer-XL \citep{dai2019transformer} with relative position encodings.
At each camera frame $k$, a small \gls{cnn} extracts depth features, which the memory encoder combines with $p_t$ and $c_t$ into a single observation latent $m_k$.
Storing one latent per camera frame instead of per control step requires five times fewer memory entries for the same time horizon.
And while typical cameras used in robotics can capture images at high frame rates, we follow prior perceptive locomotion works \citep{zhuang2023robot, cheng2024extreme, zhuang2024humanoid, luo2024pie, luo2026look} and set the frame rate to 10~Hz to increase simulation throughput during training without sacrificing any performance.
The Transformer-XL then processes $m_k$ while attending over all entries in the memory $\mathcal{B}_k$, producing the memory readout
\begin{equation}
  h_k = f_\theta(m_k, \mathcal{B}_k),
  \label{eq:readout}
\end{equation}
from which both the actions and the auxiliary predictions are computed.

Between two camera frames, $h_k$ stays constant for five time steps, so an action head relying only on $h_k$ could not react to new proprioceptive observations during that time.
To keep the policy responsive at 50 Hz, a residual encoder processes $p_t$, $c_t$, and the latest depth features at every time step into a feature vector $z_t$ that bypasses the memory backbone.
Then the action head combines $h_k$ and $z_t$ to predict the mean target joint positions, from which the action is sampled as
\begin{equation}
  a_t\sim\mathcal{N}\big(\mu_\theta(h_k,z_t),\,\sigma_\theta^2\big),
  \label{eq:action}
\end{equation}
where $\mu_\theta$ is a \gls{mlp} and $\sigma_\theta$ is a learned vector of standard deviations, as typically done in \gls{ppo}.

\subsection{Memory with Attention-Based Selection of Entries}
\label{sec:memory}

To keep GPU memory consumption and computation time reasonable during training, we limit the memory size to 200 entries.
In the original Transformer-XL \citep{dai2019transformer}, this memory is a sliding window, which at 10 Hz would hold only the last 20 s and is too short for our tasks and limits scalability in general.
We therefore divide the 200 entries into a sliding window of $K=40$ recent entries $\mathcal{W}_k$ (the last 4 s) and a pool of $C=160$ long-term entries $\mathcal{L}_k$ from any earlier point in the episode, forming the memory $\mathcal{B}_k = \mathcal{W}_k \cup \mathcal{L}_k$.
As in Transformer-XL, each stored entry $j$ holds the observation latent $m_j$, which we combine with a tag for its age, the robot's pose, and an attention score $u_j$.
To choose which long-term entries to keep, we follow H2O \citep{zhang2023h2o}, which keeps tokens with the highest accumulated attention score, and add a forgetting factor \citep{jo2024a2sf}.

Each entry starts with an attention score of $u_j=0$ when it enters the memory.
At every new camera frame $k$, we decay the scores of all entries in $\mathcal{B}_k$ and add the attention weights they receive from $k$ as
\begin{equation}
  u_j \leftarrow \lambda\, u_j + \frac{1}{H}\sum_{h=1}^{H}\alpha^{(h)}_{k,j},
  \label{eq:usage}
\end{equation}
where $\alpha^{(h)}_{k,j}$ is the attention weight from entry $k$ to entry $j$ in head $h$ of the first layer, $H$ is the number of heads, and $\lambda \in (0, 1)$ is a fixed decay factor.
The $K=40$ recent entries in $\mathcal{W}_k$ are never removed directly.
Instead, each new camera frame pushes the oldest recent entry $e$ out of $\mathcal{W}_k$, which moves directly into $\mathcal{L}_k$ as long as fewer than $C$ long-term entries are stored.
Once the memory is full, $e$ is compared against the long-term entry with the lowest score, and replaces it only if $e$'s own score is strictly higher, otherwise $e$ is dropped.
Apart from the decay factor $\lambda$, this mechanism introduces no learned parameters or extra loss, while allowing the policy to keep relevant observations far beyond the typical sliding window.

Because the attention weights change across \gls{ppo} updates and could therefore lead to different entries being removed after every update, we follow the replay masks of \citet{li2026neural} and record which entries are removed during the rollout and fix the removal of the same entries during the policy update (see Appendix~\ref{app:training} for more details).

In $\mathcal{L}_k$, two neighboring entries can be several seconds or minutes apart, so an entry's index no longer reflects how old it is.
We therefore replace Transformer-XL's index-based relative position encoding in $\mathcal{L}_k$ with a non-periodic encoding
\begin{equation}
  \tau_j = \log(\text{age}_j) - n_\theta(m_j),
\end{equation}
based on the logarithm of the entry's age minus a learned age offset from the entry's latent, allowing the policy to generalize more easily to longer horizons outside the training distribution.
Similarly, each entry carries a pose tag that tells the attention where the robot was when the entry was stored.
This pose tag stores the robot's planar position $(x, y)$ and heading at the time of storage in the robot's current frame, updated at every step by the learned odometer.
More details on the memory and its encodings can be found in Appendix~\ref{app:memory}.

\begin{figure}[!t]
  \centering
  \includegraphics[width=\columnwidth]{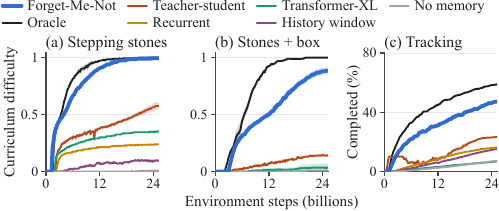}
  \caption{
    Learning curves over environment steps for stepping stones without box (a), stepping stones with box (b), and motion tracking (c), showing the median curriculum difficulty for the stepping stones tasks and the percentage of completed episodes for tracking.
  }
  \label{fig:curves}
\end{figure}

\subsection{Auxiliary Losses}
\label{sec:aux}

To help the memory encoder and backbone form structured, task-relevant representations instead of relying on the \gls{rl} rewards alone, we apply auxiliary losses to the memory readout $h_k$ during training.
Unlike the action head, the auxiliary heads $g^{(i)}_\theta$ predict privileged information targets $y^{(i)}_k$ from $h_k$ alone without the residual features $z_t$.
We weight and add the auxiliary losses to the \gls{ppo} loss and train the policy with
\begin{equation}
  \mathcal{L}(\theta) = \mathcal{L}_{\text{PPO}}(\theta) + \sum_{i} \beta_i\,\mathcal{L}_i\big(g^{(i)}_\theta(h_k),\,y^{(i)}_k\big),
  \label{eq:loss}
\end{equation}
where $\mathcal{L}_{\text{PPO}}$ is \gls{ppo}'s clipped surrogate objective, and $\mathcal{L}_i$ and $\beta_i$ are the loss and weight of the $i$-th auxiliary head.
In all three tasks, the auxiliary targets include the robot's linear velocity and a standing flag indicating whether the robot is standing still, as well as height samples around the robot.
In the stepping stones with box task, we also predict the state of the box, the state of the task, and the contacts of both hands.
In the tracking task, we additionally predict the robot's pose relative to its starting pose and to the human reference, as well as whether the robot will collide with an obstacle within the next second.
All auxiliary heads are only needed during training and can either be discarded during deployment or kept for monitoring and interpretability purposes.
We also found that using the auxiliary predictions as additional inputs to the action head did not improve performance further.

\subsection{Learned Odometer}
\label{sec:odometer}

One of the main challenges of acting on past depth images is that the robot moves after seeing them, so an old observation alone does not tell the policy where the observed scene lies relative to the robot's current pose.
We therefore introduce a learned odometer, a small \gls{gru} network separate from the Transformer-XL of the policy.
At every time step, it receives only the proprioceptive observations $p_t$, without the task command or depth image (which we found did not help), and estimates the robot's planar displacement and heading change since the previous time step.
We use this estimated displacement to transform the pose tags of all stored memory entries into the robot's current frame.
The odometer is trained with its own supervised loss against the true displacements from the simulator, while we stop the policy gradients at the pose tags.
Because the pose tags integrate these step-wise estimates over time, estimation errors accumulate while an entry stays in memory.
Unlike the auxiliary heads, the odometer runs alongside the policy at deployment.
More details on the odometer can be found in Appendix~\ref{app:odometer}.

In the tracking task, the learned odometer also helps to reduce the horizontal drift.
We estimate the pose of the reference trajectory relative to the robot by integrating the predicted robot displacements together with the displacements of the reference motion, and pass it directly to the action head, where the policy can combine it with the long-horizon perceptive memory of the memory backbone.

\subsection{Training at Scale}
\label{sec:training}

Training \OURS with \gls{ppo} \citep{schulman2017proximal} requires handling episodes much longer than a single rollout.
We collect rollouts of 512 time steps (10.24 s) across 8192 parallel environments on 8 GPUs and clear the memory only on episode resets.
The memory therefore keeps entries from previous rollouts with stopped gradients as in Transformer-XL, so gradients only flow through the current rollout (see \cref{fig:app_gradient}).
This keeps the update time constant regardless of episode length while still maintaining a long gradient horizon.
Furthermore, we train an asymmetric critic \citep{pinto2018asymmetric} on privileged simulator observations, such as the true height samples around the robot.
Instead of sharing the policy's memory, the critic uses its own Transformer-XL and memory with pose tags from the true robot displacements.
Additionally, we mirror half of the samples in each batch along the sagittal plane to encourage symmetry and improve learning efficiency.
All training hyperparameters are listed in Appendix~\ref{app:training}.
\begin{figure*}[!t]
    \centering
    \includegraphics[width=\textwidth]{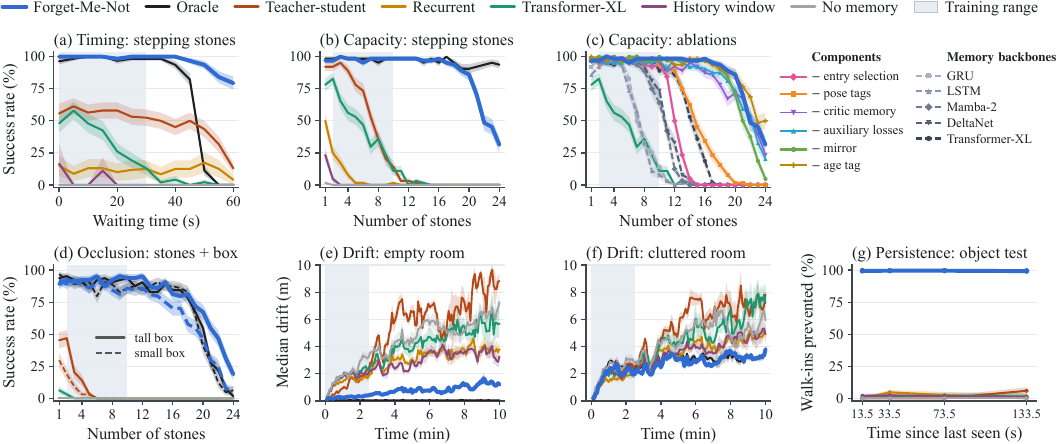}
    \caption{
        Simulation evaluation across our five memory questions, with shaded regions marking the training ranges.
        In the top row, we evaluate timing over waiting times up to 60~s (a), capacity over corridors of up to 24 stepping stones (b), and component (solid) and memory backbone (dashed) ablations on corridor length (c).
        In the bottom row, we evaluate occlusion with a small or tall carried box over up to 24 stones (d), median horizontal drift over 10~min of motion tracking in empty (e) and cluttered (f) rooms, and persistence when walking backwards toward an obstacle last seen up to 133.5~s earlier (g).
    }
    \label{fig:results}
\end{figure*}

\section{Experiments}

We investigate whether a policy trained with large-scale \gls{rl} can maintain a long-horizon visual memory and use it effectively for humanoid locomotion, loco-manipulation, and whole-body motion tracking.
To test this, we design three environments that cover these tasks and require remembering information from earlier in the episode (see \cref{fig:teaser}).
Using these environments, we study five questions about the policy's memory, evaluating each in the setting where it matters most.

\begin{itemize}
    \item \emph{Timing} asks whether the policy can use its memory to accurately track how much time has passed.
    \item \emph{Capacity} asks how much information the policy's memory can hold before it starts forgetting important details.
    \item \emph{Occlusion} asks whether the policy can rely on its memory when the camera view is partially or fully blocked, even when encountering the scene from a different angle.
    \item \emph{Drift} asks whether the policy can keep track of its position accurately over multiple minutes.
    \item \emph{Persistence} asks how long the policy can keep relevant information in its memory.
\end{itemize}

Our environments are designed to test these five aspects of memory by varying corresponding properties during training.
Because we do not assume that training can cover every scenario a robot may encounter in the real world, we also evaluate generalization beyond the properties' training ranges.

\subsection{Baselines}
\label{sec:baselines}

We compare \OURS against four baselines that represent common setups for legged locomotion with memory.
These include a \emph{recurrent} \gls{gru} policy \citep{luo2024pie}, a two-stage \emph{teacher-student} policy distilled from a privileged teacher into a recurrent network \citep{agarwal2022legged}, a \emph{history window} policy that stacks the latest depth frames \citep{yang2021learning}, and a \emph{Transformer-XL} baseline \citep{liu2025locoformer} that keeps a sliding window of the last 20~s.
All baselines are trained in the same environments, with the same rewards, and for the same number of environment steps as \OURS, with their parameter counts matched.
Appendix~\ref{app:baselines} provides additional details on all the baselines.

Finally, we include a \emph{no memory} and an \emph{oracle} policy as lower and upper bounds.
The policy without memory receives only the current observation, while the oracle uses \OURS with privileged information, such as the true height samples around the robot and privileged task states.
This oracle also acts as the teacher for the teacher-student baseline.

\subsection{Simulation and Training}
\label{sec:simulation}

We train all policies in JAX with \gls{mjx} using its Warp backend \citep{todorov2012mujoco}.
In each of the three tasks, every policy is trained for 25.2 billion environment steps on 8 L40S GPUs, which takes 50 to 65 hours for \OURS.
Full details on the environment design, rewards, and domain randomization are provided in Appendix~\ref{app:envs}.

In the stepping stones tasks, each parallel environment uses a two-stage exponential performance-based curriculum \citep{bohlinger2025multi} that moves up or down after every episode proportionally to the number of consecutive successes or failures.
The first stage scales the penalty coefficients of the reward function from 0 to their full values on the easiest course, after which the second stage raises the curriculum difficulty from 0 to 1 by shrinking the stones and widening the gaps.
\cref{fig:curves} shows the learning curves across all three tasks, plotting the median curriculum difficulty for stepping stones and the percentage of completed episodes for tracking.
Because different architectures require different amounts of compute, we also plot these curves over training hours in \cref{fig:curves_hours}.
All policies are trained with two random seeds and the results are reported as the mean and standard error across them.

\begin{figure*}[!t]
  \centering
  \includegraphics[width=\textwidth]{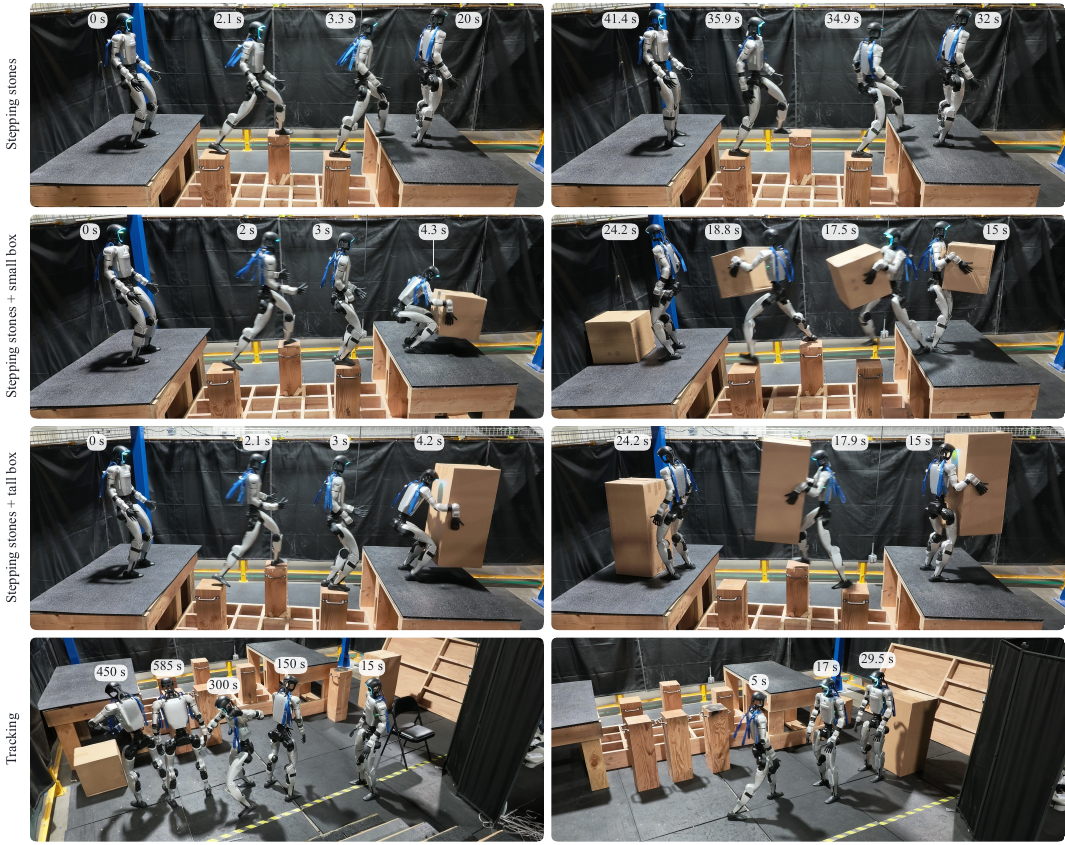}
  \caption{
    Real-world deployment of \OURS on the Unitree G1 across all tasks, with timestamps shown in each frame.
    The top three rows show stepping stones without a box, with the small box, and with the tall box (way out on the left, way back on the right), while the bottom row shows 10~min of motion tracking in a cluttered room (left) and the persistence test (right).
  }
  \label{fig:real}
\end{figure*}

\subsection{Stepping Stones}
\label{sec:stepping}

In the stepping stones (without box) task, the robot walks over a corridor of 2 to 10 stones, waits up to 30~s on the second platform, and walks backwards over the same stones.
An episode terminates early as soon as the robot falls.
\cref{fig:curves}(a) shows that \OURS reaches the same final curriculum difficulty as the oracle, while all baselines are far below it.
The policy without memory fails even at the lowest difficulty (where all stones are connected into one path) because it cannot track the waiting time.
Even when trained without waiting, it starts to fall once the stones are just a few centimeters apart, as it cannot remember or see behind itself (see \cref{fig:app_no_wait}).
In contrast, \OURS still learns to solve the task even when trained with the depth camera fully disabled on the way back, confirming that it can walk back directly from memory without any visual cues (see \cref{fig:app_blindfold}).

\subsubsection{Timing}

\cref{fig:results}(a) shows the percentage of episodes in which the robot reaches the second platform, leaves on time (10\% tolerance), and returns to the start over waiting times from 0 to 60~s.
Because the command only specifies the target waiting time, the policy has to infer how much time has passed.
\OURS stays near 100\% across the 0 to 30~s training range and still succeeds in about 80\% of episodes at 60~s.
At longer waiting times, \OURS even outperforms the oracle, which drops past 40~s as it seems to rely more on its privileged observations and therefore generalizes worse beyond the training range.
On even longer waits, \OURS keeps all way-out entries stored up to 30~min and fails mainly from timing errors or slow odometer drift rather than forgetting (see \cref{fig:app_long_waits}).
In contrast, the Transformer-XL baseline drops more and more as the waiting time gets closer to its 20~s context window.

\subsubsection{Capacity}

\cref{fig:results}(b) evaluates memory capacity over corridors of 1 to 24 stones with a 10~s wait.
\OURS matches the oracle at nearly 100\% success across the 2 to 10 stone training range and out to 18 stones, and still returns to the start platform in over 85\% of episodes on courses of 20 stones, twice as long as in training.
Beyond 20 stones, its success rate drops significantly as the 160 long-term memory slots fill up, but this can be scaled further when increasing the number of memory entries or expanding the training range (see \cref{fig:app_long_corridors}).
Every baseline falls below 20\% by 10 stones and reaches 0\% past 12 stones.

\subsection{Stepping Stones With Box}
\label{sec:box}

In the stepping stones with box task, the robot walks over the stones, waits on the second platform, lifts a small (34.5~cm cube) or tall (93~cm) box, turns 180 degrees, carries it back over the stones, and places it on the start platform.
\cref{fig:curves}(b) shows that \OURS reaches close to the top of the curriculum during training, while all baselines perform poorly.

\subsubsection{Occlusion}

\cref{fig:results}(d) shows the success rate over corridors of 1 to 24 stones for both boxes, which partially or fully block the camera view of the stones ahead (see \cref{fig:hero}).
\OURS matches the oracle across all corridor lengths for both boxes, achieving 85\% to 95\% success inside the training range and generalizing well to up to 18 stones.
Even though the tall box occludes more of the view, both \OURS and the oracle perform equally well or slightly better with it.
We speculate that carrying the tall box is slightly more robust to perturbations and that full occlusion also removes distracting visual cues on the way back.

\subsection{Tracking}
\label{sec:tracking}

In the motion tracking task, the robot tracks chains of human motions from the BONES-SEED dataset \citep{bonesstudio2026seed} lasting 150~s in training and 10~min of holdout motions in evaluation across empty and cluttered rooms with up to 60 obstacles in the scene.
\cref{fig:curves}(c) shows that \OURS completes many more episodes than any baseline in the cluttered room, behind only the oracle.

\subsubsection{Drift}

\cref{fig:results}(e) and \cref{fig:results}(f) show the median drift in the horizontal plane over 10~min, which is four times longer than in training.
In the empty room, \OURS keeps the drift around 1.2~m compared to 3.5 to 9~m for the baselines, thanks to the accuracy of our learned odometer.
In the cluttered room, where obstacles force detours around the reference trajectory, \OURS matches the oracle at roughly 3.5~m and stays well below all baselines.

\subsubsection{Persistence}

To test persistence after an object leaves the camera view, we let the robot first see an obstacle, turn away, and wait before following a reference trajectory backwards to the obstacle's position, reaching it 13.5 to 133.5~s after last seeing it.
\cref{fig:results}(g) shows that \OURS prevents walking into the obstacle in nearly 100\% of episodes for over two minutes after last seeing it, while all baselines stay close to 0\%.
Removing the long-term entries before the backward walk drops avoidance to 0\%, showing how the policy relies on its memory to avoid the obstacle.

\subsection{Ablations}
\label{sec:ablations}

We ablate each component of \OURS and the memory backbone in the stepping stones without box task by looking at their capacity in \cref{fig:results}(c) and in more detail in \cref{fig:app_ablation_curves} and \cref{fig:app_task_ablations}.
Removing the attention-based entry selection or the pose tags causes the largest drop, as older entries are overwritten or can no longer be related to the robot's pose when they were observed.
Removing mirrored batches lowers generalization, while removing critic memory, auxiliary losses, or the age tag still solves up to 18 stones, though critic memory speeds up training, and the age tag is needed to generalize to longer waiting times.

Replacing the Transformer-XL inside \OURS with parameter-matched \gls{gru}, \gls{lstm}, Mamba-2, or DeltaNet backbones drops the success rate sharply at the end of the training range, showing that compressing all past observations into a fixed-size state is not enough for long-horizon tasks.
Using a plain 20~s Transformer-XL inside \OURS improves over the Transformer-XL baseline, confirming the benefit of our other components, yet still fails by 18 stones without our attention-based entry selection and pose tags.

\subsection{Real-World Deployment}
\label{sec:real}

We deploy \OURS on a real Unitree G1 using only onboard compute.
\cref{tab:real} summarizes all real-world trials and \cref{fig:real} shows representative rollouts across all tasks.
Without a box, \OURS completes 5 of 5 trials at 10~s and 30~s waits and generalizes to 5 of 5 trials at 60~s with low timing errors (see \cref{fig:app_real_timing}).

\begin{table}[t]
  \centering
  \caption{
    Real-world trials of \OURS, with timing error defined as time on the second platform minus the waiting time.
  }
  \label{tab:real}
  \setlength{\tabcolsep}{4pt}
  \begin{tabular}{@{}llccc@{}}
    \toprule
     &  &  & Timing & Final \\
    Task & Setting & Completed & error (s) & drift (cm) \\
    \midrule
    \multirow{3}{*}{\shortstack[l]{Stepping stones\\without box}}
      & 10 s wait & 5 / 5 & $-0.35 \pm 0.03$ & -- \\
      & 30 s wait & 5 / 5 & $-0.27 \pm 0.01$ & -- \\
      & 60 s wait & 5 / 5 & $+1.15 \pm 0.09$ & -- \\
    \midrule
    \multirow{2}{*}{\shortstack[l]{Stepping stones\\with box}}
      & Small box & 6 / 6 & $+0.03 \pm 0.04$ & -- \\
      & Tall box & 6 / 6 & $+0.08 \pm 0.04$ & -- \\
    \midrule
    \multirow{2}{*}{\shortstack[l]{Motion\\tracking}}
      & 10 min chain & 3 / 3 & -- & $22 \pm 2$ \\
      & Persistence test & 5 / 5 & -- & -- \\
    \bottomrule
  \end{tabular}
\end{table}

With a box, \OURS completes 6 of 6 round trips with the small box and 6 of 6 with the tall box.
For the motion tracking task, \OURS continuously tracks chains of unseen reference motions for 10~min in 3 of 3 trials (no falls or safety stops) with an average final drift of $22 \pm 2$~cm.
Finally, we repeat the persistence test from \cref{fig:results}(g) in the real world, where \OURS passes 5 of 5 trials and avoids the previously seen obstacle from memory while walking backwards toward it.

\section{Conclusion}

We presented \OURS, a visual memory architecture for training end-to-end humanoid control policies with large-scale \gls{rl} on long-horizon tasks.
Across locomotion, loco-manipulation, and whole-body motion tracking in simulation and on the real Unitree G1, \OURS matches or approaches a privileged oracle and outperforms standard \gls{rl} memory baselines, generalizing to corridors of stepping stones and waiting times twice as long as in training, acting under heavy occlusion, and achieving 10~min of low-drift tracking while avoiding obstacles.
As our current environments remain mostly static, future work should extend our long-horizon visual memory to dynamic scenes with moving objects, enable hour-long navigation in complex scenes, apply it to challenging manipulation tasks, and use it with other exteroceptive modalities, such as LiDAR, RGB cameras, or tactile sensors.

\bibliographystyle{plainnat}
\edef\savedvfuzz{\the\vfuzz}\AddToHook{shipout/before}{\ifnum\value{page}=\numexpr\getpagerefnumber{bib:end}-1\relax\balance\global\vfuzz=3pt\fi}
\bibliography{references}
\label{bib:end}
\clearpage
\nobalance\global\vfuzz=\savedvfuzz

\appendix
\renewcommand{\dbltopfraction}{0.85}
\renewcommand{\topfraction}{0.85}
\renewcommand{\bottomfraction}{0.85}
\renewcommand{\textfraction}{0.10}
\renewcommand{\dblfloatpagefraction}{0.80}

\subsection{Memory and Architecture Details}
\label{app:memory}

\cref{tab:arch} lists the architecture hyperparameters of \OURS.
As in Transformer-XL \citep{dai2019transformer}, each memory entry caches its layer inputs from when it was observed, so only the newest camera frame passes through all six layers at 10~Hz.
In \cref{eq:usage}, we use the first-layer attention weights because the first layer attends directly to the observation latents $m_j$ rather than deeper features mixed with earlier memories.
We set the decay factor to $\lambda = 2^{-1/1320}$ (132~s half-life) in the stepping stones tasks and $\lambda = 2^{-1/250}$ (25~s half-life) in tracking, which forgets much more slowly than in \gls{llm} token pruning \citep{jo2024a2sf}.
In tracking episodes longer than 100~s, we also keep at least one long-term entry that is over 100~s old so the memory horizon does not shrink during multi-minute runs.

We encode each entry's planar pose tag $(x, y, \text{yaw})$ into a 24-dimensional feature vector $\phi_j$ using the sine and cosine of the heading, the direction of $(x, y)$ scaled by $\log(1 + r / 2\,\mathrm{m})$ for distance $r = \|(x, y)\|$, and sinusoidal features of $x$ and $y$ at five spatial scales $L \in \{0.5, 2, 8, 32, 128\}\,\mathrm{m}$.
In each Transformer-XL layer, $\phi_j$ biases the attention logits via $(q + v)^{\top} W \phi_j$ for the current query $q$, and each attention head adds a linear projection of its attention-weighted pose features to the layer output, with all pose projections initialized to zero.
For temporal encodings, recent entries in $\mathcal{W}_k$ use standard relative position embeddings, while the learned age offset $n_\theta(m_j)$ for long-term entries in $\mathcal{L}_k$ is a single linear layer.

\begin{figure}[b]
  \centering
  \includegraphics[width=\columnwidth]{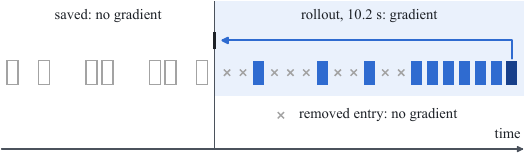}
  \caption{
    Gradient flow through the memory of \OURS during a \gls{ppo} update.
    Entries stored before the rollout are treated as constants without gradients (open squares), while entries inside the 512-step rollout (10.24~s) are recomputed with gradients (filled squares).
    Crosses indicate entries removed via recorded replay masks, which carry no gradient.
  }
  \label{fig:app_gradient}
\end{figure}

\cref{fig:app_gradient} details how gradients flow through the memory during a \gls{ppo} update.
Because each entry spends 40 frames in $\mathcal{W}_k$, at most 62 of the 160 long-term entries originate inside the current 512-step rollout, while all older entries stay fixed without gradients.
We also stop policy gradients at entry selection, the odometer displacements updating the pose tags, and the latent inputs to $n_\theta$, while training the odometer over all 512 steps under its own supervised loss.
The asymmetric critic follows the same gradient scheme with separate parameters.

\begin{table}[t]
  \centering
  \caption{Architecture hyperparameters of \OURS.}
  \label{tab:arch}
  \begin{tabular}{ll}
    \toprule
    Hyperparameter & Value \\
    \midrule
    Depth image & $72\times42$ pixels, 10~Hz \\
    Depth range & 0.2 to 4.0~m \\
    \gls{cnn} for the depth image & 16, 32, and 32 channels \\
    Memory encoder dim. & 256 \\
    Residual encoder dim. & 256 \\
    Odometer encoder input & joint positions and velocities, \\
     & angular velocity, gravity vector, \\
     & previous action, and a gait clock in \\
     & the stepping stones tasks \\
    Memory entry dim. $d$ & 256 \\
    Memory entries per second & 10 \\
    Transformer-XL layers & 6 \\
    Attention heads $H$ & 8 \\
    Feedforward dim. & 1024 \\
    Recent entries $K$ & 40 (4~s) \\
    Long-term entries $C$ & 160 \\
    Score decay half-life & 132~s (stones), 25~s (tracking) \\
    Action head & \gls{mlp}, 512, 256, and 128 units \\
    Activation & ELU \\
    Actions & 29 joint position targets, 50~Hz \\
    Auxiliary loss weights $\beta_i$ & 1.0 (velocity, standing, box), \\
     & 2.0 (stones) and 15.0 (tracking) \\
     & for height samples, \\
     & 3.0 (tracking poses), 0.5 (contact) \\
    \bottomrule
  \end{tabular}
\end{table}

\subsection{Learned Odometer and Auxiliary Predictions}
\label{app:odometer}

\begin{figure*}[t]
  \centering
  \includegraphics[width=\textwidth]{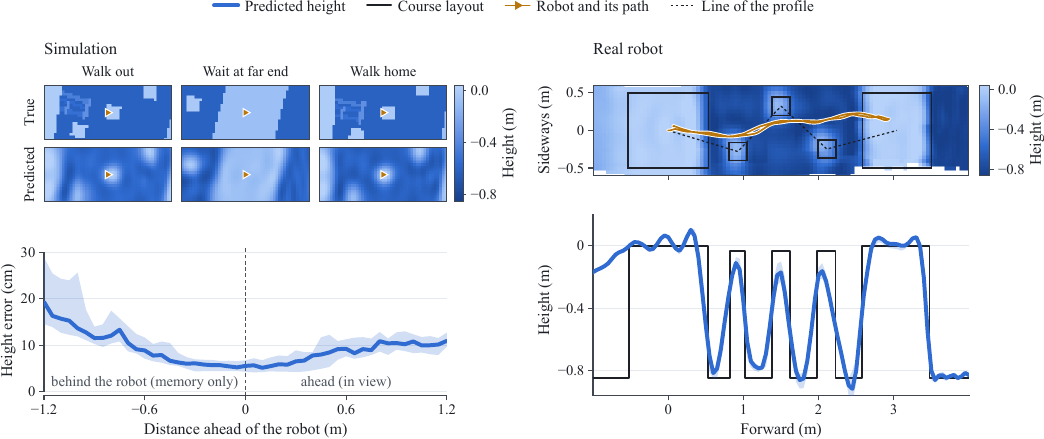}
  \caption{
    Height samples predicted by the auxiliary head in simulation at three stages of a round trip with height error over distance ahead of the robot (left), and reconstructed on the real robot as a top-down map with the learned odometer path in gold and a centerline profile (right).
  }
  \label{fig:app_aux}
\end{figure*}

In the stepping stones tasks, the odometer \gls{gru} directly predicts the step-wise planar displacement and heading change.
In tracking, we start from a leg-kinematic displacement estimate computed from joint positions, the gravity vector, and angular velocity under a stationary stance-foot assumption.
The odometer then adds a learned correction scaled by the kinematic step size, so the estimated displacement stays zero while standing still, and integrates heading directly from the angular velocity.
Its supervised loss combines step-wise displacement error with integrated pose error across the rollout, weighting the integrated term ten times higher (computed relative to the human reference trajectory in tracking).

On the real Unitree G1, the learned odometer tracks the 30~s wait stepping stones round trip accurately (gold path in \cref{fig:app_aux}), ending 0.12~m from the start after reaching 2.92~m at the second platform.
At the end of the 588.5~s real-world tracking walk in \cref{fig:real}, its final position agrees within 0.06~m of the measured final position (0.19~m versus 0.13~m from the start mark).
In simulation over 10~min trajectories in the empty room, the odometer reaches 1.19~m median position error (1.14~m on the second seed) and 30 degrees median heading error (31 degrees on the second seed), mostly caused by the constant angular velocity bias randomized in $[-0.1, 0.1]$ degrees per second per episode.

\cref{fig:app_aux} also shows the height samples predicted by the auxiliary head from the memory readout $h_k$.
In simulation, these predictions stay accurate beneath, ahead of, and behind the robot where the terrain exists only in memory, and on the real robot they reconstruct the stepping stones course accurately.
Because most height samples in tracking fall on the flat floor, we increase their auxiliary loss weight from $\beta_i = 2.0$ to $\beta_i = 15.0$.
The auxiliary linear velocity head only shapes $h_k$ during training and is separate from the deployed odometer.

\subsection{Training Details}
\label{app:training}

\begin{table}[t]
  \centering
  \caption{Hyperparameters of \gls{ppo} across all tasks.}
  \label{tab:ppo}
  \begin{tabularx}{\columnwidth}{@{}l>{\raggedright\arraybackslash}X@{}}
    \toprule
    Hyperparameter & Value \\
    \midrule
    Parallel environments & 8192 \\
    Rollout length & 512 time steps \\
    Batch size & 4.2 million samples ($8192 \times 512$) \\
    Epochs per iteration & 4 \\
    Minibatches per epoch & 32 \\
    Iterations & 6000 \\
    Total environment steps & 25.2 billion \\
    Discount factor $\gamma$ & 0.99 \\
    GAE $\lambda$ & 0.7 (stones), 0.95 (tracking) \\
    Clip range & 0.1 \\
    Entropy coefficient & 0.002 (stones), 0.001 (tracking) \\
    Learning rate & $4\cdot10^{-4}$ to $10^{-5}$ \\
    Learning rate schedule & cosine over 6000 iterations \\
    Maximum gradient norm & 3.0 \\
    Optimizer & Adam \\
    \bottomrule
  \end{tabularx}
\end{table}

\cref{tab:ppo} lists the \gls{ppo} hyperparameters used across tasks.
We train all policies in mixed precision on 8 L40S GPUs with a shared cosine learning rate schedule for the policy and critic.

Because each \gls{ppo} iteration takes multiple minibatch gradient steps over the same rollout, updating attention weights mid-iteration would change which memory entries are dropped and cause the importance ratio to compare action probabilities conditioned on different memories.
Following \citet{liao2025gkv} and \citet{li2026neural}, we log the dropped entry index at every camera frame during rollout collection and replay the same removals across all update epochs.

\begin{figure}[t]
  \centering
  \includegraphics[width=\columnwidth]{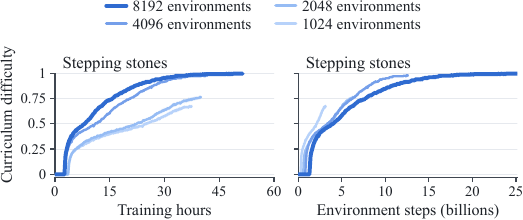}
  \caption{
    Scaling ablations of \OURS in stepping stones without box across 8192, 4096, 2048, and 1024 parallel environments (on 8, 4, 2, and 1 GPUs) over training hours (left) and environment steps (right).
  }
  \label{fig:app_gpu_count}
\end{figure}

\begin{figure}[t]
  \centering
  \includegraphics[width=\columnwidth]{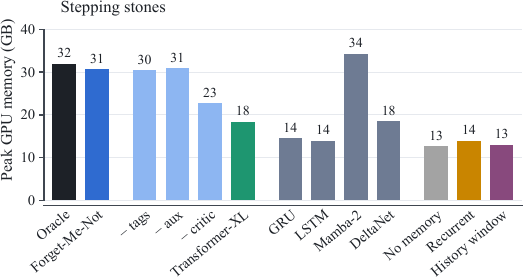}
  \caption{
    Peak per-GPU memory during 8-GPU training in stepping stones without box, including ablations removing the pose tags, auxiliary losses, and critic memory.
  }
  \label{fig:app_vram}
\end{figure}

\cref{fig:app_gpu_count} ablates the number of parallel environments and GPUs (1024 environments per GPU, using 8, 8, 16, and 32 minibatches per epoch for 1, 2, 4, and 8 GPUs).
Although fewer environments take more gradient updates per step and progress slightly faster over environment steps, scaling to 4096 and 8192 environments across 4 and 8 GPUs substantially cuts wall-clock training time, whereas 1024 and 2048 environments progress much more slowly over the same number of hours.
\begin{figure*}[t]
  \centering
  \includegraphics[width=\textwidth]{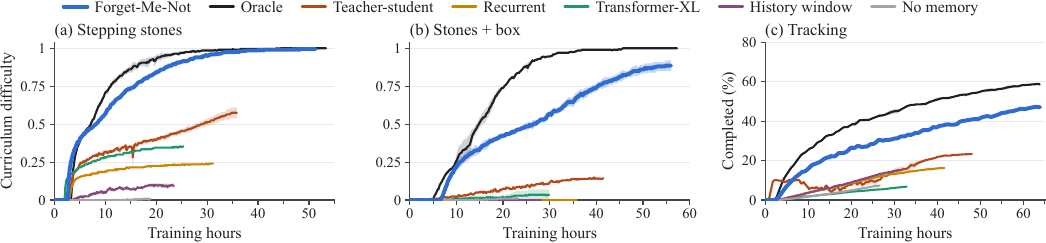}
  \caption{
    Learning curves of \cref{fig:curves} plotted over wall-clock training hours for stepping stones without box (a), stepping stones with box (b), and motion tracking (c).
  }
  \label{fig:curves_hours}
\end{figure*}
\cref{fig:app_vram} compares peak per-GPU memory during 8-GPU training, showing that \OURS fits comfortably on standard datacenter GPUs, uses less memory than Mamba-2, and pays its largest extra memory cost for the separate critic memory.

\subsection{Baselines}
\label{app:baselines}

All four baselines match the parameter count of \OURS within 2\% and omit the learned odometer, pose tags, auxiliary losses, critic memory, and mirrored batches, receiving the leg-kinematic step directly in tracking.
The \emph{recurrent} baseline uses a single \gls{gru} layer of 1267 hidden units over \gls{cnn} depth features, proprioception, and the task command, while passing current proprioception to the action head \citep{luo2024pie}.
The \emph{teacher-student} baseline distills the privileged oracle into this same recurrent architecture \citep{agarwal2022legged, cheng2024extreme, zhuang2024humanoid}.
The \emph{history window} baseline feeds a feedforward policy the current depth frame stacked with the nine preceding frames \citep{yang2021learning, imai2021vision}.
The \emph{Transformer-XL} baseline uses six layers with a sliding window of 200 entries (20~s at 10~Hz) \citep{liu2025locoformer}.
The \emph{no memory} policy drops the memory backbone entirely, while the \emph{oracle} adds privileged height samples and base linear velocity in all tasks, box state, lift state, and hand contacts in the box task, and relative reference and obstacle poses in tracking.

\cref{fig:curves_hours} replots the learning curves of \cref{fig:curves} over wall-clock training hours rather than environment steps.
Even accounting for per-step compute differences across architectures, \OURS trains efficiently and stays well ahead of every baseline across all three tasks.

\subsection{Additional Ablations}
\label{app:ablations}

\begin{table}[t]
  \centering
  \caption{Memory backbones compared in the ablations of \OURS and total policy parameter counts.}
  \label{tab:cores}
  \setlength{\tabcolsep}{4pt}
  \begin{tabular}{llc}
    \toprule
    Memory backbone & Size & Parameters \\
    \midrule
    \OURS & 6 layers, dim. 256, 8 heads & 6.72 M \\
    \gls{gru} & 1184 hidden units & 6.48 M \\
    \gls{lstm} & 1024 hidden units & 6.59 M \\
    Mamba-2 & 12 layers, dim. 256, state dim. 64 & 6.55 M \\
    DeltaNet & 6 layers, dim. 256, 8 heads & 6.49 M \\
    Transformer-XL (20~s) & 6 layers, dim. 256, 8 heads & 6.49 M \\
    \bottomrule
  \end{tabular}
\end{table}

\begin{figure}[b]
  \centering
  \includegraphics[width=\columnwidth]{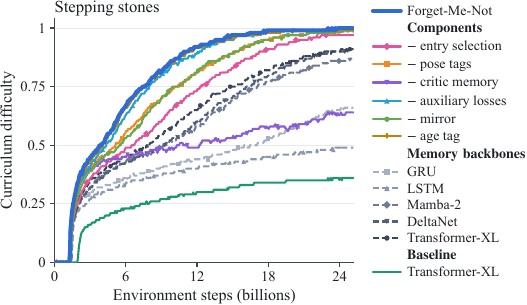}
  \caption{
    Learning curves of component (solid) and memory backbone (dashed) ablations in stepping stones without box over environment steps.
  }
  \label{fig:app_ablation_curves}
\end{figure}

In our memory backbone ablations (\cref{sec:ablations}), we keep all other components and hyperparameters of \OURS fixed and replace only the memory backbone (\cref{tab:cores}), with 5.20 to 5.31 million parameters per backbone.
Mamba-2 \citep{dao2024transformers} uses 12 layers because each block has roughly half the parameters of a Transformer layer, while DeltaNet \citep{yang2024parallelizing} keeps six layers and replaces attention with a delta-rule linear update.
In the stepping stones tasks, \gls{lstm}, Mamba-2, DeltaNet, and plain Transformer-XL run at 10~Hz while \gls{gru} runs at 50~Hz, and in tracking all recurrent backbones run at 50~Hz.
\cref{fig:app_ablation_curves} shows the stepping stones learning curves for all component and memory backbone ablations, where removing critic memory or swapping the memory backbone slows training most.

\begin{figure}[b]
  \centering
  \includegraphics[width=\columnwidth]{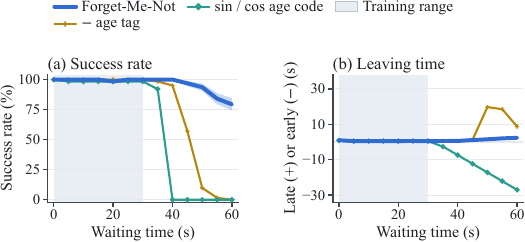}
  \caption{
    Ablations of the age tag in stepping stones without box over waiting time, showing success rate (a) and leaving-time error relative to the commanded wait (b), with shaded training ranges and one standard error bands.
  }
  \label{fig:app_age_code}
\end{figure}

\begin{figure}[b]
  \centering
  \includegraphics[width=\columnwidth]{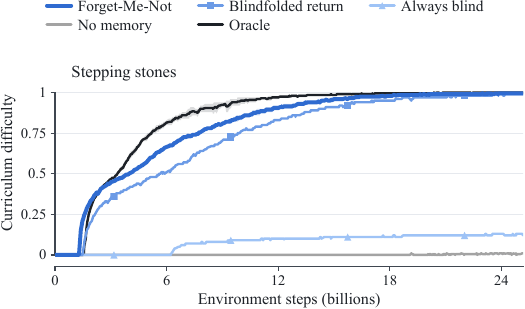}
  \caption{
    Learning curves in stepping stones without box when invalidating depth images on the way back (Blindfolded return) or throughout the episode (Always blind), compared with \OURS, the oracle, and no memory.
  }
  \label{fig:app_blindfold}
\end{figure}

\cref{fig:app_age_code} compares our logarithmic age tag against removing the age tag and using a periodic sinusoidal encoding.
While all variants track waiting times inside the training range, only the non-periodic logarithmic age tag keeps leaving-time error near zero out to 60~s, whereas removing the age tag causes late departures and a periodic sinusoidal encoding leaves early and drops to zero by 40~s.

\cref{fig:app_blindfold} tests a blindfolded evaluation where all depth images are invalidated from a random time during the wait until episode end, alongside a control where depth is invalidated throughout the entire episode (always blind).
The blindfolded policy still reaches the full curriculum difficulty of 1.0, matching standard \OURS and the oracle, while the always-blind control plateaus around 0.12 and no memory stays at zero.

\begin{figure*}[t]
  \centering
  \includegraphics[width=\textwidth]{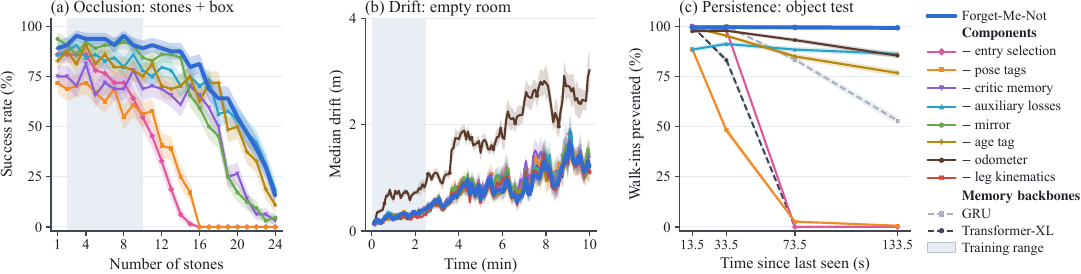}
  \caption{
    Component (solid) and memory backbone (dashed) ablations of \OURS in stepping stones with box over corridor length (a), median tracking drift over 10~min in the empty room (b), and object persistence in tracking (c), with shaded training ranges and one standard error bands.
  }
  \label{fig:app_task_ablations}
\end{figure*}

\begin{figure}[t]
  \centering
  \includegraphics[width=\columnwidth]{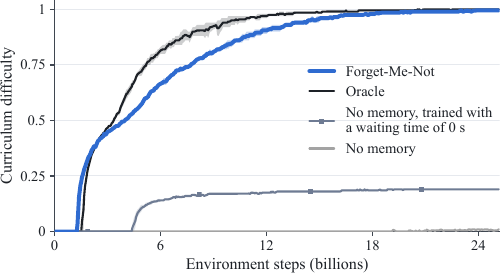}
  \caption{
    Learning curves in stepping stones without box, comparing \OURS and the oracle against policies without memory trained with up to 30~s wait and with a 0~s wait.
  }
  \label{fig:app_no_wait}
\end{figure}

\cref{fig:app_task_ablations} reports ablations for stepping stones with box (a), empty-room tracking drift (b), and object persistence in tracking (c).
Under occlusion (a), removing attention-based entry selection or pose tags leads to complete failure by 16 stones, while removing critic memory or mirrored batches lowers the success rate and generalization past 16 to 18 stones.
In empty-room tracking (b), removing the learned odometer is the only ablation that strongly increases 10~min drift (to roughly 3.0~m compared to 1.2~m for \OURS), whereas removing the leg-kinematic step or other components stays close to \OURS.
In object persistence (c), removing entry selection or pose tags, or switching to a plain 20~s Transformer-XL, drops avoidance to zero by 73.5~s, and switching to a \gls{gru} drops to around 53\% by 133.5~s.
The remaining component ablations stay near \OURS, with removing the odometer, auxiliary losses, or age tag still keeping avoidance above 77\% at 133.5~s.

\cref{fig:app_no_wait} compares \OURS and the oracle against a policy without memory trained directly with a 0~s wait.
Even without waiting, the no-memory policy plateaus around 0.19 curriculum difficulty (versus 0.0 with waiting and 1.0 for \OURS and the oracle), confirming that memory is still required for the backward walk alone.

\subsection{Memory Inspection and Scaling}
\label{app:analysis}

\begin{figure*}[t]
  \centering
  \includegraphics[width=\textwidth]{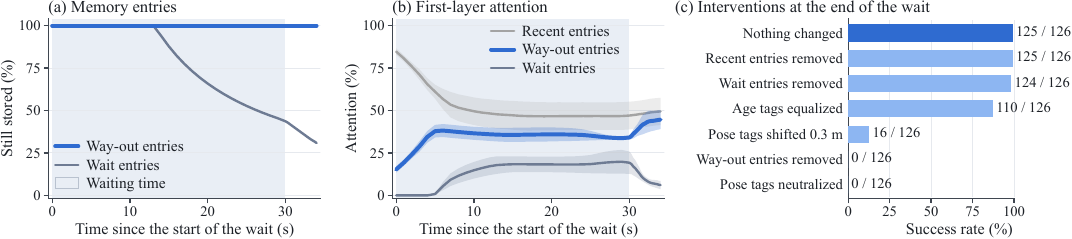}
  \caption{
    Memory inspection in stepping stones without box during and after a 30~s wait, showing the percentage of stored memory entries (a), first-layer attention share (b), and the success rate across 126 episodes under interventions at the end of the wait (c).
  }
  \label{fig:memory}
\end{figure*}

\begin{figure*}[t]
  \centering
  \includegraphics[width=\textwidth]{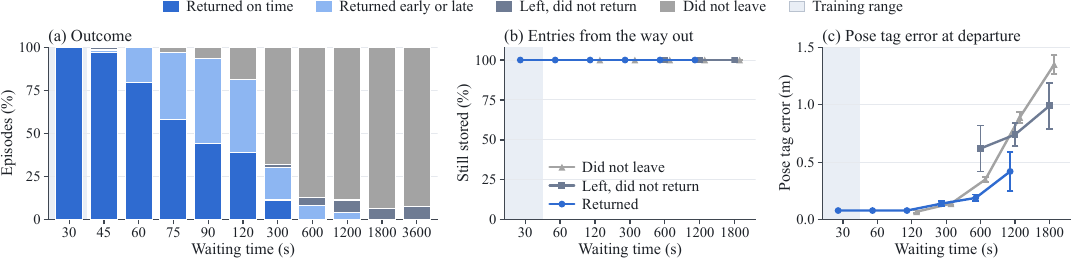}
  \caption{
    Long waiting-time analysis of \OURS (trained up to 30~s) in stepping stones without box, showing episode outcomes up to 3600~s (a), percentage of way-out memory entries still stored at departure or episode end (b), and pose tag position error at departure grouped by episode outcome (c).
  }
  \label{fig:app_long_waits}
\end{figure*}

\begin{figure*}[t]
  \centering
  \includegraphics[width=\textwidth]{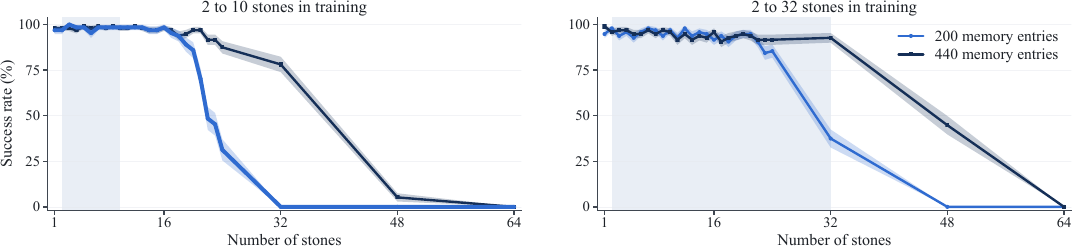}
  \caption{
    Scaling \OURS from 200 to 440 memory entries in stepping stones without box, evaluating corridors up to 64 stones when trained on 2 to 10 stones (left) and 2 to 32 stones (right), with shaded training ranges.
  }
  \label{fig:app_long_corridors}
\end{figure*}

\cref{fig:memory} inspects which memory entries \OURS keeps (a) and attends to (b) during a 30~s wait, and tests interventions at the end of the wait across 126 episodes (c).
By the end of the wait, \OURS keeps all entries from the way out while dropping over half of the waiting entries, and directs most of its first-layer long-term attention to those way-out entries on the way back.
Removing the way-out entries or neutralizing their pose tags drops the success rate to zero, and shifting their pose tags by 0.3~m drops completion to 16 of 126 episodes, whereas removing recent or waiting entries has almost no effect.

\cref{fig:app_long_waits} evaluates \OURS (trained up to 30~s) on waiting times up to 3600~s.
Over 80\% of episodes still walk back to the start platform after 120~s and about 30\% after 300~s, with a few succeeding after 600 to 1200~s, while longer waits fail mostly by not leaving the second platform rather than falling (a).
Across all outcomes, 100\% of the way-out entries stay in memory up to 1800~s (b).
Meanwhile, slow odometer drift while standing causes pose tag error at departure to grow with waiting time (c), staying around 0.2 to 0.4~m in episodes that still walk back at 600 to 1200~s compared to 0.6 to 0.75~m in episodes that leave and fail, and reaching 1.0 to 1.35~m by 1800~s.

\cref{fig:app_long_corridors} evaluates scaling \OURS from 200 to 440 memory entries and expanding the corridor training range to 2 to 32 stones.
Because longer corridors introduce more terrain to store, 440 entries clearly extend capacity beyond 200, keeping a success rate near 80\% at 32 stones on the 2 to 10 stone training range and staying above 90\% across 2 to 32 stones while generalizing further on the wider range.

\subsection{Environment Details}
\label{app:envs}

\begin{table}[t]
  \centering
  \caption{Reward terms of the stepping stones without box task.}
  \label{tab:reward_s}
  \begin{tabular}{lr}
    \toprule
    Term & Weight \\
    \midrule
    Alive & 1.0 \\
    Linear velocity tracking & 2.5 \\
    Angular velocity tracking & 1.0 \\
    Gait rhythm & 5.0 \\
    Progress over the stepping stones & 1.8 \\
    Foothold on a stone & 15.0 \\
    Touchdown precision & 15.0 \\
    Waiting on the second platform & 25.0 \\
    \midrule
    Action rate & $-2.0$ \\
    Base angular velocity (roll and pitch) & $-1.0$ \\
    Base orientation & $-10.0$ \\
    Foot orientation & $-5.0$ \\
    Feet too close & $-10.0$ \\
    Default pose & $-0.5$ \\
    Foot on the edge of a stone & $-8.0$ \\
    Foot overhang & $-8.0$ \\
    Foot too close to the side of a stone & $-8.0$ \\
    Low torso & $-8.0$ \\
    Touchdown impact & $-0.5$ \\
    Fast touchdown & $-50.0$ \\
    Joint velocity & $-0.1$ \\
    Joint acceleration & $-0.0015$ \\
    Step of the joint targets & $-0.006$ \\
    Jolt of the joint targets & $-0.1$ \\
    Step of the torques & $-0.02$ \\
    Torque near its limit & $-1.0$ \\
    Torque into a joint position limit & $-71.3$ \\
    Motor winding heat & $-0.25$ \\
    \bottomrule
  \end{tabular}
\end{table}

\begin{table}[t]
  \centering
  \caption{Reward terms of the tracking task.}
  \label{tab:reward_t}
  \begin{tabular}{lr}
    \toprule
    Term & Weight \\
    \midrule
    Joint positions & 4.0 \\
    Upper body positions & 4.0 \\
    Leg positions & 4.0 \\
    Body orientations & 1.0 \\
    Body linear velocities & 1.0 \\
    Body angular velocities & 1.0 \\
    Torso orientation & 3.56 \\
    Torso position & 0.5 \\
    Torso position (wide) & 0.5 \\
    Nearness to the human motion & 12.0 \\
    Closing in on the human motion & 4.0 \\
    \midrule
    Action rate & $-0.1$ \\
    Joint position limits & $-10.0$ \\
    Self-collision & $-1.0$ \\
    Torque near its limit & $-1.0$ \\
    Near miss of an object & $-30.0$ \\
    Touch of an object & $-1000.0$ \\
    Limb near an object & $-9.17$ \\
    Feet position error & $-40.0$ \\
    Foot contact mismatch & $-4.0$ \\
    Extra foot contact change & $-10.0$ \\
    \bottomrule
  \end{tabular}
\end{table}

\subsubsection{Stepping Stones Without and With Box}

In both stepping stones tasks, stones are placed with randomized lateral offsets between two platforms inside a cluttered room with up to three 2.4~m walls, one or two staircases (2 to 8 steps), one to four pillars, and extra blocks beside the corridor that add visual distractors without blocking the path.
After each episode, the curriculum advances on a completed round trip and steps back on failure by 0.01 times the number of consecutive identical outcomes.

Without a box, commanded waiting times are sampled up to 20~s in 75\% of episodes and between 20~s and 30~s in the remaining 25\%.
The reward terms are listed in \cref{tab:reward_s}.
Episodes terminate on falls, stepping into a gap, or lack of progress.
In \cref{fig:results}(a), the on-time tolerance is relaxed from 10\% to 2~s for waits shorter than 20~s.
In the box task, waiting times stay below 20~s, and episodes sample the tall box in two thirds of trials and the small box in one third.
Because the carried tall box sits inside the depth camera's minimum range, it blocks valid depth readings of the stones ahead.
Box episodes add reaching, lifting, carrying, and placing rewards with weights between 1.0 and 8.0 on top of \cref{tab:reward_s}, and also terminate if the box is dropped.

\subsubsection{Tracking}
\label{app:tracking}

Reference motions chain BONES-SEED segments \citep{bonesstudio2026seed} of at least 2~s using 1~s transitions.
Half of the segments end with a 0.5 to 2.0~s pause, and backward and sideways clips are upsampled so roughly 14\% of the motion is backward walking.
The task command provides current and upcoming reference frames in the motion's local frame, while the action head receives the relative reference pose from the learned odometer (\cref{sec:odometer}).

Episodes take place inside a 10~m by 10~m area without outer walls, sampling an empty room in 25\% of training episodes, a landmark room with 3 to 8 off-path obstacles in 25\%, and a cluttered room in 50\%.
Cluttered rooms reach an obstacle density of 0.19 to 0.50 per square meter within 1.5~m of the path, with half of the obstacles placed directly on the reference trajectory.
Obstacles are visible from 1~m away and include crates, low boxes, pillars, cabinets, walls, chairs, tables (20\%), box stacks (15\%), stairs and platforms (10\%), and low beams 0.40 to 0.60~m high (10\%).
Obstacles are placed on backward or sideways segments only if they were visible earlier, with about 31\% of path encounters occurring 5 to 120~s after leaving view.
In a quarter of training episodes, the reference starts 2 to 5~m ahead of the robot so the policy learns to catch up.

\begin{figure*}[t]
  \centering
  \includegraphics[width=\textwidth]{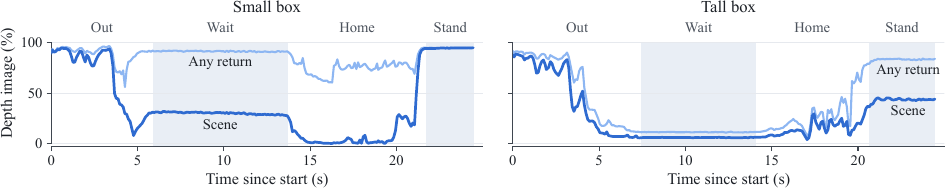}
  \caption{
    Share of the depth image with valid depth (closer than 3.9~m) and showing the scene beyond the box (0.5 to 3.9~m) during the real-world small box (left) and tall box (right) round trips of \cref{fig:real}.
    Shaded regions mark standing periods.
  }
  \label{fig:app_real_box}
\end{figure*}

Episodes terminate on falls or obstacle contact (including stepping onto a stair), and during training also if heading deviates by more than 45 degrees or ankle or wrist height deviates by more than 0.25~m, while horizontal drift alone never terminates an episode.
The reward terms are listed in \cref{tab:reward_t}, where the position target slides around blocking obstacles and moves back toward the robot afterward.

\subsubsection{Domain Randomization}

\begin{figure}[b]
  \centering
  \includegraphics[width=\columnwidth]{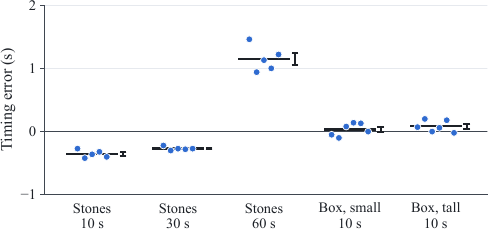}
  \caption{
    Timing error of every real-world trial in \cref{tab:real}, measured as the time the robot stays on the second platform minus the waiting time.
    Black lines mark the mean with one standard error.
  }
  \label{fig:app_real_timing}
\end{figure}

Domain randomization is centered on our Unitree G1, combining random velocity pushes up to 1~m/s, 40~ms joint velocity averaging, velocity-dependent joint velocity noise, and damped post-touchdown oscillations scaled between 0 and 0.9 of unfiltered real sensor noise.
We also randomize IMU pitch offsets and angular velocity biases, as well as depth camera latency, holes, blurred edges, dropped frames, and minimum depth range.
In the stepping stones tasks, episodes also terminate if motor winding heat exceeds a thermal cutoff.

\subsection{Real-World Deployment}
\label{app:real}

In the real-world stepping stones trials of \cref{tab:real} and \cref{fig:real}, both tasks use the same zigzag course, where a trial counts as completed once the robot stands back on the start platform, and waiting times are read from leg joint velocity logs without an external motion capture system.
\cref{fig:app_real_box} quantifies camera occlusion during the 24.5~s box trials of \cref{fig:real}.
On the way out, 90\% (small box) and 82\% (tall box) of the depth image shows the scene beyond 0.5~m, dropping to 6\% and 14\% while carrying the box back (and 6\% while waiting with the tall box).
\cref{fig:app_real_timing} breaks down all 27 individual stepping stones and box timing errors from \cref{tab:real}, showing that every trial inside the training range stays within 0.5~s (and within 0.25~s with boxes).

In real-world motion tracking, the robot follows a 588.5~s chain of six reference motions inside a 5.9~m by 7.45~m room containing a chair, the small and tall boxes, stone pillars, and the stepping stones platforms, stairs, and dividers along the walls.
Final horizontal drift is measured between the robot's stopping position and the reference endpoint.
In the real-world persistence test, the small box stands 3.85~m ahead of the start mark.
The robot walks 2.4~m toward it, turns 180 degrees, waits 11~s (keeping the box out of view for roughly 12 to 17~s), and then follows a 2.4~m backward reference ending 0.9~m past the box's front face.
A trial passes if the robot completes the sequence without falling and stops before walking into the box.

\end{document}